\documentclass[10pt]{article}

\usepackage{microtype}
\usepackage{graphicx}
\usepackage{subcaption}
\usepackage{booktabs}
\usepackage{amsmath}
\usepackage{amssymb}
\usepackage{mathtools}
\usepackage{amsthm}
\usepackage{msft_preprint}

\usepackage[capitalize,noabbrev]{cleveref}

\theoremstyle{plain}
\newtheorem{proposition}{Proposition}[section]

\usepackage[T1]{fontenc}
\usepackage{xurl}
\usepackage{enumitem}
\setlist[itemize]{leftmargin=*}
\usepackage{colortbl}
\definecolor{oursrow}{HTML}{EAF3FB}
\definecolor{lossgray}{HTML}{6B7280}
\definecolor{sdgray}{HTML}{7A828E}
\newcommand{\myname}{S1bylSense}
\newcommand{\se}[1]{{\fontsize{5.2}{6}\selectfont\textcolor{sdgray}{$\pm$#1}}}

\newif\ifscholarrefs
\newread\scholardb
\openin\scholardb=references.bib
\ifeof\scholardb\else
  \readline\scholardb to \firstscholarline
  \ifeof\scholardb\else\scholarrefstrue\fi
\fi
\closein\scholardb

\title{\textcolor{msaccent}{S1}bylSense: Recursive Verifier Improvement\\ with System~1 as Compute Investor}
\author{Yifei Xu, Rakshanda Agarwal, Leonardo de Oliveira Nunes,\\
  Emre K{\i}c{\i}man, Ranveer Chandra, Tusher Chakraborty}
\affiliation{Microsoft Frontier Tuning\quad Correspondence: \href{mailto:yifexu@microsoft.com}{yifexu@microsoft.com}}
\date{December 2026}

\hypersetup{
  pdftitle={S1bylSense: Recursive Verifier Improvement with System 1 as Compute Investor},
  pdfauthor={Yifei Xu, Rakshanda Agarwal, Leonardo de Oliveira Nunes, Emre Kiciman, Ranveer Chandra, Tusher Chakraborty}
}

\begin{document}

\maketitle

\begin{abstract}
  Verifiers are essential for scaling autonomous agents through reinforcement learning, test-time scaling, data synthesis, and evaluation, yet manually authoring them across open-ended environments does not scale. Generating verifiers without ground truth poses two coupled challenges: grounding proposed verifiers for \emph{soundness} and expanding \emph{coverage} to catch hidden failure modes. We formulate verifier grounding as a \emph{compute-investment problem} and show theoretically that probability calibration and resolution, rather than standalone decision accuracy, govern expected investment return. This motivates deploying a single-pass System~1 (S1) decision model not as a substitute for a System~2 (S2) reasoning model, but as a calibrated \emph{compute investor} governing S2 grounding. We instantiate this paradigm in \textbf{\myname{}}, where S1 invests S2 sandbox exploration and verifier revision in uncertain proposals while withholding compute on already sound verifiers. Coupled with iterative \emph{adversarial probing} to expose new failure modes, \myname{} performs recursive verifier improvement to build reusable grounded verifier suites without oracle trajectories. Across all six enterprise domains of AutomationBench, \myname{} outperforms ground-truth-free baselines in discriminativeness and guidance quality and delivers top-tier judgment accuracy on a favorable quality-cost Pareto frontier, with ablations demonstrating the distinct contributions of S1 compute investment and adversarial probing.
\end{abstract}

\begin{figure*}[t]
  \centering
  \includegraphics[width=\textwidth]{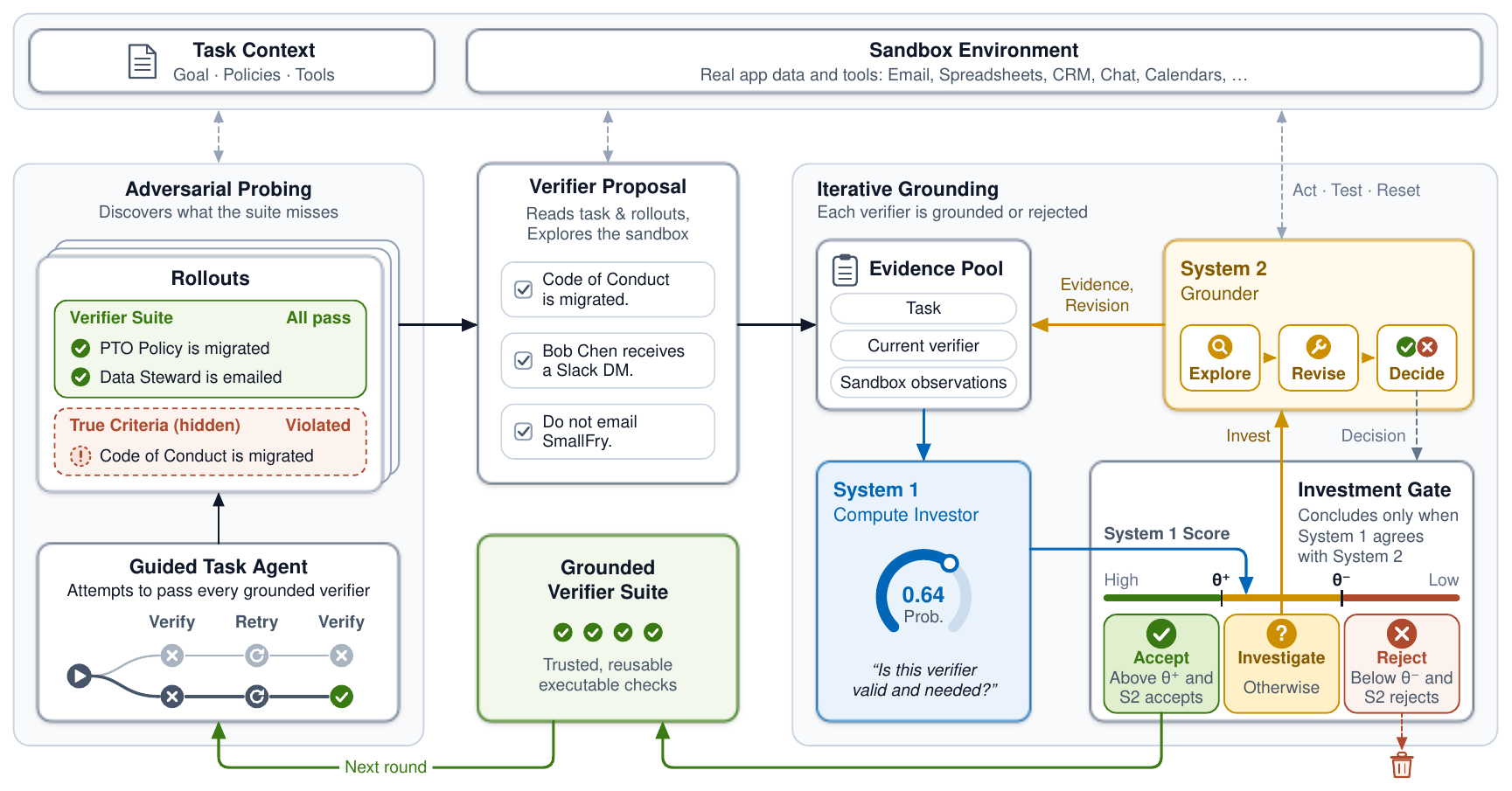}
  \caption{\textbf{Overview of \myname{}.} Without oracle trajectories or human labels, \myname{} constructs a reusable grounded verifier suite across iterative rounds inside a sandbox environment: (1) verifier proposal (center), which explores the sandbox and, after the initial round, inspects probing rollouts to draft atomic executable verifiers; (2) \emph{Iterative Grounding} (right), where each proposed verifier enters an evidence pool containing the task, current verifier, and sandbox observations, a System~1 compute investor scores the evidence pool, and the investment gate concludes when System~1 agrees with System~2 or otherwise allocates compute to the System~2 grounder to explore, revise, and decide on the verifier; and (3) \emph{Adversarial Probing} (left), where a guided task agent attempts to pass every verifier in the grounded suite, producing rollouts that expose missed task criteria for the next round.}
  \label{fig:method}
\end{figure*}
\section{Introduction}
\label{sec:intro}

Autonomous agents increasingly tackle complex, multi-step tasks across web, coding, operating-system, and enterprise environments \citep{zhou2024webarena,xie2024osworld,yao2024taubench,shepard2026automationbench}. Scaling these agents through agentic reinforcement learning, test-time scaling, data synthesis, and automated evaluation \citep{cobbe2021training,zheng2023judging,snell2024scaling,guo2025deepseekr1} relies on executable verifier suites: collections of atomic executable verifiers, each checking a distinct task criterion. Yet manually engineering task-specific verifier suites across open-ended workflows does not scale, motivating automated verifier generation directly from task specifications, sandbox environments, and unlabeled task attempts \citep{xu2026ucoe,zhang2026veritas,yin2026verifierbench}.

Generating a verifier suite without ground truth poses two coupled challenges: \emph{soundness}, ensuring every verifier enforces a genuinely required task criterion, and \emph{coverage}, capturing all required aspects of task completion. Existing approaches either rely on ground-truth references, which are rarely available in open-ended domains, or propose verifiers from task specifications and unlabeled task attempts, often contrasting trajectories to surface behavioral differences \citep{chen2023codet,shen2026rrd,zhang2026ctt,xu2026ucoe}. While this readily produces an initial pool of proposed verifiers, \emph{grounding} each verifier for soundness is immediately critical: verifiers drafted from unlabeled attempts inevitably conflate required task criteria with incidental artifacts of particular trajectories, so including ungrounded verifiers corrupts evaluation and misleads optimization \citep{yin2026verifierbench}. On the other hand, even when individual verifiers are grounded, \emph{discovering} the full set of required criteria remains a blind spot: a proposer can only guard against failure modes it anticipates or observes, leaving unseen failure modes unverified.

For grounding, determining whether a proposed verifier reflects a genuinely required task criterion is straightforward with oracle trajectories: any verifier violated by a valid reference is unsound. Without oracle trajectories, grounding must establish true task intent directly from the sandbox environment, where an obligation or policy exception may be implied only in a prior chat channel or internal document, or a literal constraint may be stricter than valid completions require. Verifying intent against a large environment therefore demands extensive agentic exploration and substantial compute. Yet exploring every proposed verifier uniformly is both wasteful and counterproductive: spending extra compute on already sound verifiers not only burns budget, but also risks \emph{overthinking} that degrades valid constraints \citep{zhou2026overthinking}, whereas suspicious, high-risk verifiers genuinely need deep investigation. Strategic compute investment is thus essential, yet relying on a System~2 (S2) reasoning model to regulate its own exploration falls short: S2 exploration is costly, and single-sample chain-of-thought stochasticity makes its self-estimated confidence unstable \citep{xiong2024can,damani2025rlcr}.

Recent System~1 (S1) decision models score structured options in a single forward pass \citep{antunes2026ndm,allahyar2026glide}, and existing frameworks predominantly treat them as inexpensive substitutes for S2 \citep{li2026fast,li2026anys1,lai2026jevrsi}. In open-ended verifier grounding, however, S1 cannot replace S2: it cannot query tools or explore sandbox state, and standalone decision models struggle to locate failures and verify complex agent trajectories \citep{shan2026as1bench}. We challenge this paradigm by formulating verifier grounding as a \emph{compute-investment problem}: deciding at each step whether to invest another S2 grounding step or withhold compute. We provide a theoretical demystification showing that \emph{probability calibration} and \emph{resolution} \citep{murphy1973new,kull2015novel,perezlebel2023beyond}, rather than standalone decision accuracy \citep{schervish1989general,devroye1996probabilistic,hernandezorallo2012unified}, govern expected compute-investment return. Dedicated S1 architectures are trained or distilled under proper scoring objectives to emit calibrated probabilities over structured options \citep{antunes2026ndm,allahyar2026glide}, whereas outcome-trained S2 reasoning models conditioned on a single chain of thought often state near-certain confidence even when wrong \citep{shao2024deepseekmath,guo2025deepseekr1,xiong2024can,damani2025rlcr}. This motivates deploying an S1 model as a calibrated \emph{compute investor} deciding whether S2 should invest or withhold grounding compute on each proposed verifier.

For discovery, expanding verifier coverage requires surfacing hidden failure modes that never appear in initial task attempts. Because a proposer can only write verifiers for failure modes it anticipates or observes, criteria discovery depends on actively eliciting unseen failures across rounds. We introduce iterative \emph{adversarial probing}: in each round, a guided task agent conditioned on the cumulative grounded verifier suite attempts to satisfy every existing verifier with minimal effort while skipping unverified requirements. Clearing previously captured criteria leaves undiscovered failure modes exposed for the next verifier proposal pass to formalize into new verifiers. Together, S1-invested grounding and iterative adversarial probing progressively build a suite of sound verifiers with broad coverage.

We instantiate this approach in \textbf{\myname{}}, a framework for recursive verifier improvement (RVI) in agentic tasks (\cref{fig:method}). Evaluated across all six enterprise domains of AutomationBench \citep{shepard2026automationbench}, \myname{} outperforms ground-truth-free baselines (CodeT \citep{chen2023codet}, Chasing the Tail \citep{zhang2026ctt}, RRD \citep{shen2026rrd}, and Veritas \citep{zhang2026veritas}) across offline Best-of-$N$ selection, ROC-AUC, score correlation, and online verifier-guided task completion \citep{madaan2025pdr,kim2026agenticpdr}, delivering top-tier judgment accuracy on a favorable quality-cost Pareto frontier. Controlled ablations further demonstrate the distinct contributions of S1 compute investment over alternative compute-allocation strategies and iterative adversarial probing.

Our main contributions are threefold:
\begin{itemize}
  \item \textbf{System~1 for compute investment.} We formulate verifier grounding as a compute-investment problem (\cref{sec:theory}), propose S1 as a compute investor alongside S2 as explorer, and show that probability calibration and resolution govern expected investment return (\cref{prop:regret,prop:brier}).
  \item \textbf{The \myname{} framework.} We instantiate the grounding and discovery pipeline in \myname{} (\cref{sec:method}), combining S1 compute investment under interpretable stopping thresholds with S2 sandbox grounding and iterative adversarial probing to build a reusable grounded verifier suite.
  \item \textbf{Empirical evaluation.} Across all six AutomationBench domains (\cref{sec:experiments}), \myname{} outperforms ground-truth-free baselines across selection, ROC-AUC, score correlation, and guided completion, delivering top-tier judgment accuracy on a favorable quality-cost Pareto frontier, with ablations demonstrating the distinct contributions of S1 compute investment and adversarial probing.
\end{itemize}
\section{Verifier Grounding as a Compute-Investment Problem}
\label{sec:theory}

Grounding a proposed verifier without oracle trajectories requires active sandbox exploration, raising a central question: how should we model the return of investing additional exploration compute, and what determines whether an allocation policy succeeds? Below, we formulate verifier grounding as a compute-investment problem in model-agnostic terms before instantiating it within \myname{} (\cref{sec:method}).

\subsection{Problem Setup}
\label{sec:theory-setup}

\textbf{Iterative grounding checkpoints and transition dynamics.}
For a given proposed verifier, grounding seeks to determine whether it enforces a sound task criterion (accepting it, or revising a defective verifier into a sound one) or should be dropped. Because agent exploration unfolds sequentially across tool interactions, we model grounding across discrete \emph{checkpoints} ($t \ge 0$), where each exploration round between checkpoints gathers new environment observations, may revise the verifier, and updates a provisional grounding decision. At any checkpoint, let $H$ denote the current state, consisting of the task specification, the current verifier $\phi$, the accumulated environment observations, and a provisional decision $v \in \{+1, -1\}$ (accept or drop, treating an unverified initial proposal at $t = 0$ as provisionally accepted). Let $Z \in \{0, 1\}$ indicate whether the current provisional outcome $(v, \phi)$ is already optimal and needs no further grounding ($Z = 1$), versus remaining suboptimal ($Z = 0$) because further exploration could correct a misjudgment or repair a defective yet required verifier, with true conditional optimality probability
\[
  p = \Pr(Z = 1 \mid H).
\]
A \emph{confidence estimator} outputs an estimate $\hat{p}(H) \in [0, 1]$ of $p$ (abbreviated $\hat{p}$), while a \emph{compute-investment policy} $\pi(H) \in \{0, 1\}$ observes $H$ and decides whether to invest another round of exploration ($\pi(H) = 1$) or finalize immediately ($\pi(H) = 0$). Suppose an additional exploration round turns a suboptimal outcome into an optimal one with probability $a > 0$ (via verdict correction or verifier repair) and degrades an already optimal outcome with probability $b \ge 0$, common across states.\footnote{Uniform $(a, b)$ is a simplifying assumption; \cref{prop:regret,prop:brier} continue to hold under state-dependent transition rates $(a(H), b(H))$ (see \cref{app:proofs}).} The expected single-round improvement at state $H$ is
\begin{equation}
  g(p) = a(1 - p) - b p = a - (a + b)p.
  \label{eq:expected-gain}
\end{equation}
As $p$ rises from $0$ to $1$, $g(p)$ decreases from $a$ to $-b$, creating a \emph{two-sided} trade-off around the break-even point $\frac{a}{a + b}$. When $p$ is low, investing another round yields positive expected gain by capturing corrections and repairs. Conversely, when $p$ is high and $b > 0$, expected gain turns negative: withholding compute prevents overthinking that degrades already sound verifiers.

\textbf{Net return and investment regret.}
At each checkpoint, under myopic metareasoning \citep{russell1991principles}, the agent evaluates one state $H$ at a time against a compute price $\lambda \ge 0$, representing the minimum expected accuracy gain required to justify spending one additional exploration round. The compute-penalized net return of a compute-investment policy $\pi$ is
\begin{equation}
  J_\lambda(\pi) = \mathbb{E}\bigl[\pi(H)\bigl(g(p) - \lambda\bigr)\bigr].
  \label{eq:net-utility}
\end{equation}
Maximizing $J_\lambda(\pi)$ pointwise yields the \emph{oracle compute-investment policy}
\begin{equation}
  \pi^*_\lambda(H) = \mathbf{1}\bigl[g(p) > \lambda\bigr] = \mathbf{1}\!\left[p < \frac{a - \lambda}{a + b}\right].
  \label{eq:oracle-policy}
\end{equation}
Because $p$ is unobserved at runtime, a practical \emph{estimated compute-investment policy} substitutes $\hat{p} = \hat{p}(H)$:
\begin{equation}
  \hat{\pi}_\lambda(H) = \mathbf{1}\bigl[g(\hat{p}) > \lambda\bigr] = \mathbf{1}\!\left[\hat{p} < \frac{a - \lambda}{a + b}\right].
  \label{eq:estimated-policy}
\end{equation}
Here $\hat{p}$ governs compute allocation while the true probability $p$ determines realized net return $J_\lambda(\hat{\pi}_\lambda)$. We measure the return lost by $\hat{\pi}_\lambda$ relative to the oracle policy via its \emph{investment regret}, $J_\lambda(\pi^*_\lambda) - J_\lambda(\hat{\pi}_\lambda) \ge 0$.

\subsection{What Determines the Compute-Investment Return?}
\label{sec:theory-calibration}

Substituting $\hat{p}$ for $p$ sacrifices return only when estimation error pushes $g(\hat{p})$ across the price threshold $\lambda$, bounding investment regret directly by the accuracy of $\hat{p}$ as a probability estimate \citep{devroye1996probabilistic} (proofs and exact threshold-averaged identities appear in \cref{app:proofs}).

\begin{proposition}[\textbf{Investment regret bound}]
\label{prop:regret}
For any compute price $\lambda \ge 0$,
\begin{equation}
\begin{aligned}
  0 \le J_\lambda(\pi^*_\lambda) - J_\lambda(\hat{\pi}_\lambda)
  &\le (a + b)\,\mathbb{E}\bigl[|p - \hat{p}|\bigr] \\
  &\le (a + b)\sqrt{\mathbb{E}\bigl[(p - \hat{p})^2\bigr]}.
\end{aligned}
\end{equation}
\end{proposition}

Because the true conditional probability $p$ is unobserved during training, \cref{prop:brier} connects $\mathbb{E}[(p - \hat{p})^2]$ directly to an observable confidence-estimation objective, illustrated via the calibration-refinement decomposition of Brier loss \citep{brier1950verification,murphy1973new,kull2015novel,perezlebel2023beyond} on binary outcomes $Z \in \{0, 1\}$.

\begin{proposition}[\textbf{Calibration and resolution govern investment return}]
\label{prop:brier}
Let $r(\hat{p}) = \mathbb{E}[Z \mid \hat{p}]$ denote the conditional correctness rate among states assigned confidence report $\hat{p}$. The observable Brier loss decomposes as
\begin{equation}
\begin{aligned}
  \mathbb{E}\bigl[(\hat{p} - Z)^2\bigr]
  &= \underbrace{\mathbb{E}\bigl[p(1 - p)\bigr]}_{\text{irreducible uncertainty}} \\
  &\quad + \underbrace{\mathbb{E}\bigl[(\hat{p} - r(\hat{p}))^2\bigr]}_{\text{calibration error}}
   + \underbrace{\mathbb{E}\bigl[(p - r(\hat{p}))^2\bigr]}_{\text{resolution gap}},
\end{aligned}
\label{eq:brier-decomp}
\end{equation}
where the last two terms sum to $\mathbb{E}[(p - \hat{p})^2]$. Substituting \cref{eq:brier-decomp} into \cref{prop:regret} bounds investment regret uniformly across every compute price $\lambda \ge 0$:
\begin{equation}
\begin{aligned}
  0 &\le J_\lambda(\pi^*_\lambda) - J_\lambda(\hat{\pi}_\lambda) \\
  &\le (a + b)\sqrt{
    \underbrace{\mathbb{E}\bigl[(\hat{p} - r(\hat{p}))^2\bigr]}_{\text{calibration error}} +
    \underbrace{\mathbb{E}\bigl[(p - r(\hat{p}))^2\bigr]}_{\text{resolution gap}}
  }.
\end{aligned}
\end{equation}
\end{proposition}

\textbf{Calibration and resolution determine investment return.}
\Cref{prop:regret,prop:brier} make the statistical properties governing compute-investment return transparent:
\begin{itemize}
  \item \textbf{Calibration error} ($\mathbb{E}[(\hat{p} - r(\hat{p}))^2]$) measures whether the estimator's average score matches the true correctness probability at each confidence level ($\hat{p} \approx r(\hat{p})$), enabling reliable threshold decisions without labeled post-hoc recalibration.
  \item \textbf{Resolution gap} ($\mathbb{E}[(p - r(\hat{p}))^2] = \operatorname{Var}(p) - \operatorname{Var}(r(\hat{p}))$, the grouping loss) measures how effectively $\hat{p}$ distinguishes high-certainty decisions from genuinely uncertain ones ($r(\hat{p}) \approx p$); collapsing predictions onto extreme $\{0, 1\}$ endpoints blends distinct uncertainty levels together and destroys resolution.
  \item \textbf{Even a poorer decision-maker can be a strong investor.} Making a binary decision only requires identifying which outcome is more likely, whereas allocating compute effectively across operating points requires calibrated, well-resolved probabilities across $[0, 1]$. Consequently, a model with lower standalone grounding accuracy can still be a stronger confidence estimator and achieve higher compute-investment return.
\end{itemize}

\textbf{Takeaway: confidence estimation as the optimization target.}
Training a policy directly for a single compute-investment threshold $\frac{a - \lambda}{a + b}$ is brittle: the target decision boundary shifts whenever the compute price $\lambda$ or downstream error preferences change (\cref{sec:method-grounding}), requiring retraining for each operating point. Moreover, when averaged across operating thresholds, expected investment regret is directly proportional to $\mathbb{E}[(p - \hat{p})^2]$ (\cref{app:proofs}), so calibration error and resolution gap capture the exact multi-threshold investment loss rather than merely a loose upper bound. Training $\hat{p}$ with a confidence-estimation loss such as Brier loss or binary cross-entropy \citep{gneiting2007strictly} therefore replaces a brittle threshold objective with a smooth, label-only target whose unique optimum $\hat{p} = p$ drives investment regret to zero across all operating points.

\begingroup
\let\originput\input
\renewcommand{\input}[1]{\ifstrequal{#1}{figures/1-method-overview}{}{\originput{#1}}}
\section{\myname{}: System~1 Compute Investment and Adversarial Probing}
\label{sec:method}

\begin{figure*}[t]
  \centering
  \includegraphics[width=\textwidth]{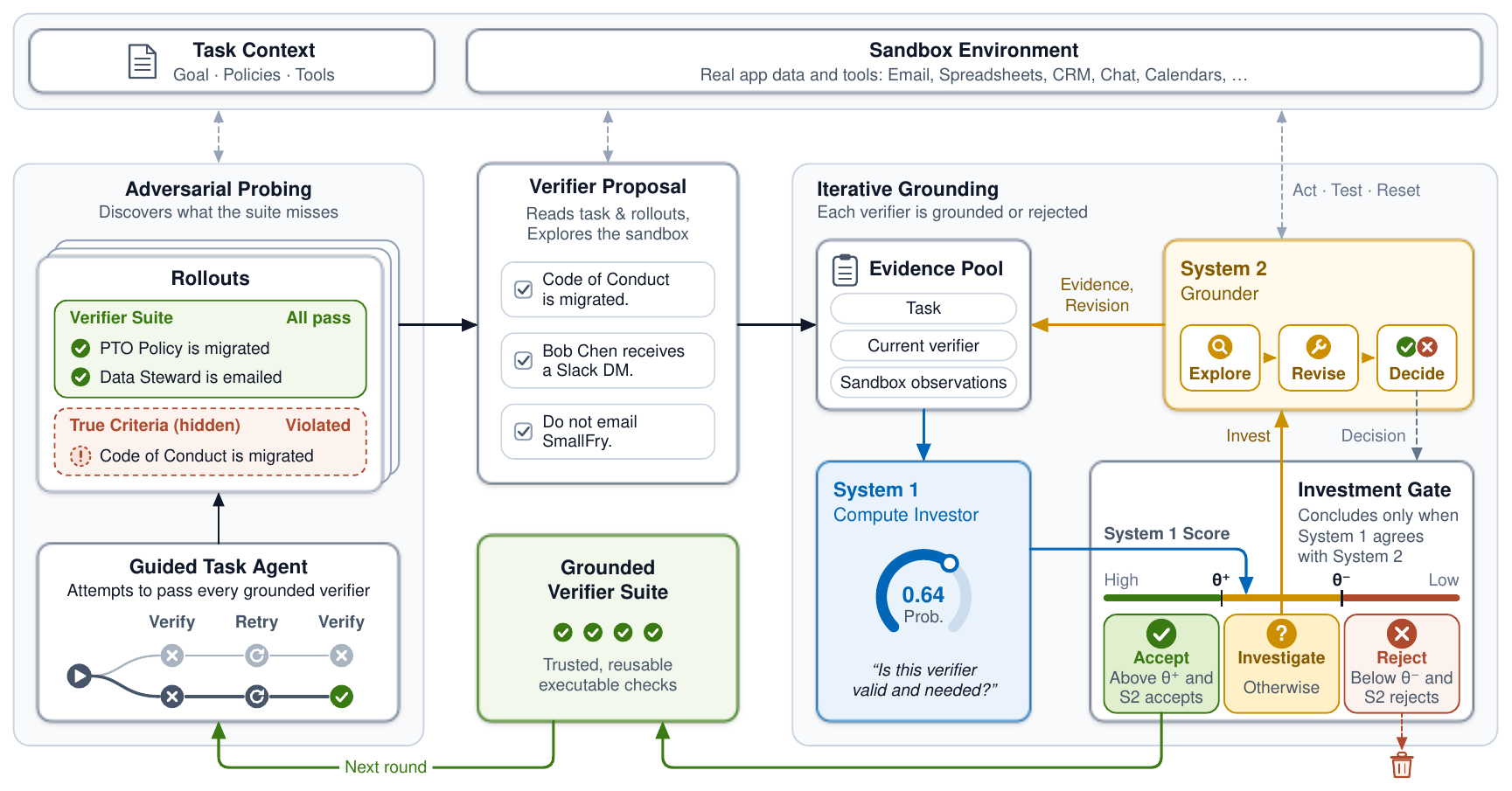}
  \caption{\textbf{Overview of \myname{}.} Without oracle trajectories or human labels, \myname{} constructs a reusable grounded verifier suite across iterative rounds inside a sandbox environment: (1) verifier proposal (center), which explores the sandbox and, after the initial round, inspects probing rollouts to draft atomic executable verifiers; (2) \emph{Iterative Grounding} (right), where each proposed verifier enters an evidence pool containing the task, current verifier, and sandbox observations, a System~1 compute investor scores the evidence pool, and the investment gate concludes when System~1 agrees with System~2 or otherwise allocates compute to the System~2 grounder to explore, revise, and decide on the verifier; and (3) \emph{Adversarial Probing} (left), where a guided task agent attempts to pass every verifier in the grounded suite, producing rollouts that expose missed task criteria for the next round.}
  \label{fig:method}
\end{figure*}

Conventional deployments of System~1 (S1) decision models treat them as lower-cost substitutes for System~2 (S2) language models \citep{li2026fast,li2026anys1,lai2026jevrsi}. \Cref{sec:theory} identifies a distinct role governed by confidence calibration and resolution rather than standalone decision accuracy, motivating \myname{}, where an S1 model serves as a \emph{compute investor} governing S2 sandbox grounding inside an iterative verifier discovery loop (\cref{fig:method}).

\subsection{Overview}
\label{sec:method-overview}

Given a \emph{Task Context} (goals, policies, and available tools) and a \emph{Sandbox Environment} exposing real application data, read/write tools, and a deterministic assertion executor, \myname{} builds a reusable \emph{Grounded Verifier Suite} without reference solutions or hidden graders. As illustrated in \cref{fig:method}, \myname{} performs recursive verifier improvement by feeding each round's grounded suite back into the next round across three coupled components: (1) \emph{Verifier Proposal}, which explores the sandbox and inspects rollouts to draft candidate atomic verifiers; (2) \emph{Iterative Grounding}, which investigates and revises each proposed verifier against the sandbox before accepting sound verifiers into the suite or rejecting unsound ones; and (3) \emph{Adversarial Probing}, where a \emph{Guided Task Agent} conditioned on the current grounded verifier suite discovers unseen failure modes that the suite misses to produce new rollouts for the next round. The full procedure is summarized in \cref{alg:sibylsense} (\cref{app:algorithm}).

\textbf{Role attribution.}
Because compute-investment return depends on confidence calibration and resolution (\cref{sec:theory-calibration}) rather than standalone decision accuracy, \myname{} assigns complementary roles to S1 and S2 within iterative grounding:
\begin{itemize}
  \item \textbf{System~1 as compute investor.} Proper-scored S1 decision models emit calibrated probabilities over structured options in a single forward pass \citep{antunes2026ndm,allahyar2026glide}. \myname{} deploys an S1 model to score only the objective \emph{Evidence Pool}, investing S2 compute where it pays while withholding compute on already sound verifiers to prevent overthinking.
  \item \textbf{System~2 as explorer and decision-maker.} S2 actively explores cloned sandboxes, tests and revises candidate verifiers, and makes the accept-or-reject decision, a role S1 cannot replace because single-pass models cannot issue tool queries and struggle to verify complex trajectories \citep{shan2026as1bench}. Although next-token log-likelihood pretraining is proper \citep{kadavath2022language}, outcome-trained S2 reasoning models conditioned on a single chain of thought often state near-certain confidence even when wrong \citep{shao2024deepseekmath,guo2025deepseekr1,xiong2024can,damani2025rlcr}, making S2 a strong explorer but a poor compute investor.
\end{itemize}

\subsection{System~1-Invested Iterative Grounding}
\label{sec:method-grounding}

\textbf{Evidence pool.}
Each proposed verifier enters an objective \emph{Evidence Pool} containing only the task context, the current verifier (alongside peer verifiers in the suite), and accumulated sandbox observations (\cref{fig:method}). At the initial checkpoint ($t = 0$), the evidence pool starts from zero-cost deterministic pre-test observations on the initial sandbox alongside shared read observations from proposal. Candidate task rollouts, S2's reasoning prose, and S2's provisional decision never enter the evidence pool: keeping S1 blind to rollouts avoids conformity to solver habits, and withholding S2 prose and verdicts prevents tone sycophancy so S1 provides an independent cross-family signal.

\textbf{Compute investment and stopping thresholds.}
At each checkpoint, the \emph{System~1 Compute Investor} evaluates the evidence pool and outputs a single calibrated score $\hat{s}_t \in [0, 1]$ estimating whether the current verifier is valid and task-required. Because verifier generation trades off \emph{soundness} against \emph{coverage}, we assign a soundness penalty $\alpha_+ > 0$ for admitting an unsound verifier and a coverage penalty $\alpha_- > 0$ for dropping a required verifier \citep{elkan2001foundations}. Extending \cref{sec:theory} to these penalties yields two coupled stopping thresholds directly on S1's score (proof in \cref{app:proofs}).

\begin{proposition}[\textbf{Interpretable stopping thresholds}]
\label{prop:asymmetric}
Under soundness and coverage penalties $(\alpha_+, \alpha_-)$, checkpoint-local improvement and spoilage rates $(a_t, b_t)$, and compute price $\lambda_t \ge 0$, the optimal local compute-investment rule at checkpoint $t$ finalizes the provisional outcome $(v_t, \phi_t)$ if and only if
\begin{equation}
  \bigl(v_t = +1 \;\land\; s \ge \theta^+_t\bigr) \;\lor\; \bigl(v_t = -1 \;\land\; s \le \theta^-_t\bigr),
  \label{eq:asym-oracle}
\end{equation}
where
\begin{equation}
  \theta^+_t = \frac{a_t\alpha_+ - \lambda_t}{a_t\alpha_+ + b_t\alpha_-}, \qquad
  \theta^-_t = \frac{b_t\alpha_+ + \lambda_t}{a_t\alpha_- + b_t\alpha_+}.
  \label{eq:theta-pair}
\end{equation}
\end{proposition}

\Cref{prop:asymmetric} directly instantiates the \emph{Investment Gate} (\cref{fig:method}). Combining S1's score with S2's provisional decision, the gate concludes immediately when S1 agrees with S2 beyond the corresponding threshold; if S1 disagrees with S2 or falls inside the uncertain middle band, it invests another S2 exploration round up to a checkpoint cap (\cref{alg:sibylsense}, lines~15 to~22). Throughout, S1 governs compute investment while grounding decisions ultimately rely on S2. Crucially, the thresholds in \cref{eq:theta-pair} are transparent and controllable without retraining: $(a_t, b_t)$ reflect expected per-round exploration dynamics; raising compute price $\lambda$ narrows the middle investigation band to conserve compute, whereas lowering $\lambda$ widens it; and raising the soundness penalty $\alpha_+$ shifts both thresholds upward to enforce higher soundness, whereas raising the coverage penalty $\alpha_-$ shifts them downward to preserve broader coverage.

\textbf{Grounding and revising.}
Whenever the investment gate allocates compute, the \emph{System~2 Grounder} investigates the verifier inside an isolated sandbox clone (\emph{Act}, \emph{Test}, \emph{Reset}; \cref{fig:method}). Pure binary filtering over a frozen draft cannot repair a required task criterion whose predicate, field name, or matching rule is slightly misspecified. S2 therefore actively queries records, mutates cloned sandbox state, tests the verifier against counterfactual worlds, and can revise a flawed or overly rigid verifier into a sound executable verifier before outputting its accept-or-reject decision (\emph{Explore}, \emph{Revise}, \emph{Decide}). Only the updated verifier and objective sandbox observations return to the evidence pool for the next checkpoint, while S2's decision passes directly to the investment gate.

\subsection{Verifier Proposal and Adversarial Probing}
\label{sec:method-probing}

\textbf{Verifier proposal.}
In round $r = 0$, \emph{Verifier Proposal} drafts an initial pool of atomic executable verifiers directly from the task context and read-only sandbox exploration without generating task rollouts, avoiding early trajectory bias while saving rollout compute. In subsequent rounds ($r \ge 1$), the proposer inspects the probing rollouts alongside the current grounded verifier suite to draft new non-duplicate verifiers targeting newly exposed failure modes. While shared read observations from round $0$ enter the evidence pool, task rollouts feed only proposal and never enter iterative grounding (\cref{fig:method}).

\textbf{Adversarial probing.}
Initial verifiers drafted before execution only cover obligations immediately salient from static inspection, leaving hidden failure modes unguarded. In each round $r \ge 1$, \emph{Adversarial Probing} (\cref{fig:method}) runs a \emph{Guided Task Agent} conditioned on the cumulative grounded verifier suite, instructed to satisfy every existing verifier with minimal effort while skipping unverified task requirements (stopping a probing chain once it passes the entire current suite). Whenever this shortcut-seeking agent passes the existing suite while leaving true task obligations unfulfilled, its rollouts expose concrete blind spots for the next verifier proposal pass to close. Across rounds, iterative grounding for \emph{soundness} and adversarial probing for \emph{coverage} reinforce one another: grounding and revision prevent unsound or overly strict verifiers from misdirecting probing, while rollout-driven probing steadily exposes unseen criteria beyond the initial proposal pass.

\endgroup
\section{Experiments}
\label{sec:experiments}

\begin{table*}[t]
\centering
\caption{\textbf{Main results on AutomationBench (\myname{} vs.\ ground-truth-free baselines).} Left: offline verifier quality across all six enterprise domains ($100$ tasks each; $600$ total), reporting Best-of-$N$ selection pass rate, ROC-AUC, conjunctive $\text{BA}_{\text{norm}}$, within-task Pearson $r$, and full-pipeline build cost. Right: verifier-guided task completion pass rate and lift $\Delta$ over base GPT-6.2 Sol (high) Pass@1 ($45.33\%$).}
\label{tab:main}
\scriptsize
\setlength{\tabcolsep}{3.8pt}
\begin{tabular}{@{}lrrrrrrrp{1pt}rrrrp{1pt}rr@{}}
\toprule
 & \multicolumn{7}{c}{\textbf{BoN selection (\%)} $\uparrow$} & & \textbf{ROC-AUC} & \textbf{BA$_{\text{norm}}$} & \textbf{Pearson} & \textbf{Build} & & \multicolumn{2}{c}{\textbf{Guided completion}} \\
\cmidrule(lr){2-8} \cmidrule(lr){15-16}
\textbf{Method} & Fin & HR & Mkt & Ops & Sales & Supp & \textbf{All} & & (\%) $\uparrow$ & (\%) $\uparrow$ & $r$ $\uparrow$ & (\$/t) $\downarrow$ & & \textbf{Pass} (\%) $\uparrow$ & $\Delta$ (pp) $\uparrow$ \\
\midrule
\textcolor{lossgray}{Random selection} & \textcolor{lossgray}{49.0} & \textcolor{lossgray}{27.1} & \textcolor{lossgray}{39.1} & \textcolor{lossgray}{45.1} & \textcolor{lossgray}{47.9} & \textcolor{lossgray}{31.4} & \textcolor{lossgray}{39.93} & & \textcolor{lossgray}{\textemdash} & \textcolor{lossgray}{\textemdash} & \textcolor{lossgray}{\textemdash} & \textcolor{lossgray}{\textemdash} & & \textcolor{lossgray}{\textemdash} & \textcolor{lossgray}{\textemdash} \\
\textcolor{lossgray}{Oracle@96} & \textcolor{lossgray}{78.0} & \textcolor{lossgray}{68.0} & \textcolor{lossgray}{76.0} & \textcolor{lossgray}{77.0} & \textcolor{lossgray}{75.0} & \textcolor{lossgray}{60.0} & \textcolor{lossgray}{72.33} & & \textcolor{lossgray}{\textemdash} & \textcolor{lossgray}{\textemdash} & \textcolor{lossgray}{\textemdash} & \textcolor{lossgray}{\textemdash} & & \textcolor{lossgray}{\textemdash} & \textcolor{lossgray}{\textemdash} \\
\textcolor{lossgray}{GPT-6.2 Sol high (Pass@1)} & \textcolor{lossgray}{\textemdash} & \textcolor{lossgray}{\textemdash} & \textcolor{lossgray}{\textemdash} & \textcolor{lossgray}{\textemdash} & \textcolor{lossgray}{\textemdash} & \textcolor{lossgray}{\textemdash} & \textcolor{lossgray}{\textemdash} & & \textcolor{lossgray}{\textemdash} & \textcolor{lossgray}{\textemdash} & \textcolor{lossgray}{\textemdash} & \textcolor{lossgray}{\textemdash} & & \textcolor{lossgray}{45.33} & \textcolor{lossgray}{\textemdash} \\
\textcolor{lossgray}{No verifier (Unguided refine)} & \textcolor{lossgray}{\textemdash} & \textcolor{lossgray}{\textemdash} & \textcolor{lossgray}{\textemdash} & \textcolor{lossgray}{\textemdash} & \textcolor{lossgray}{\textemdash} & \textcolor{lossgray}{\textemdash} & \textcolor{lossgray}{\textemdash} & & \textcolor{lossgray}{\textemdash} & \textcolor{lossgray}{\textemdash} & \textcolor{lossgray}{\textemdash} & \textcolor{lossgray}{\textemdash} & & \textcolor{lossgray}{46.67} & \textcolor{lossgray}{+1.33\se{0.6}} \\
\midrule
CodeT ($m{=}1, n{=}8$) & \underline{58.6} & 51.9 & 47.2 & 51.0 & 54.4 & 34.3 & 49.57\se{0.4} &  & \underline{71.5}\se{0.5} & \textbf{+39.7}\se{1.0} & \underline{+0.401}\se{0.007} & \underline{\$0.51} &  & 48.71 & +3.37\se{0.3} \\
CodeT ($m{=}8, n{=}64$) & 57.4 & \textbf{55.6} & 46.4 & 50.0 & 53.4 & 34.0 & 49.48\se{0.4} &  & 71.4\se{0.5} & +36.6\se{1.0} & \underline{+0.401}\se{0.006} & \$3.90 &  & 48.58 & +3.25\se{0.4} \\
CTT ($R_4$) & 55.7 & 49.8 & 34.9 & 46.3 & 44.9 & \underline{34.8} & 44.39\se{0.7} &  & 59.7\se{0.7} & +2.2\se{0.6} & +0.188\se{0.008} & \$2.55$^\dagger$ &  & 42.69 & $-$2.64\se{0.8} \\
CTT-Exec ($R_2$)$^\ast$ & 56.5 & 49.1 & 46.2 & 51.8 & 54.7 & 30.8 & 48.18\se{0.7} &  & 66.4\se{0.9} & +9.6\se{1.2} & +0.334\se{0.010} & \$1.11 &  & 49.03 & +3.69\se{0.8} \\
CTT-Exec ($R_4$) & 56.6 & 46.5 & 41.4 & 48.9 & 52.5 & 31.1 & 46.16\se{0.7} &  & 64.8\se{0.8} & +6.3\se{1.2} & +0.304\se{0.009} & \$1.36 &  & 47.86 & +2.53\se{0.7} \\
RRD & 55.1 & 54.9 & 41.1 & \underline{55.2} & 55.9 & \textbf{36.4} & \underline{49.77}\se{0.6} &  & 65.3\se{0.7} & +1.8\se{0.9} & +0.252\se{0.008} & \$5.49$^\ddagger$ &  & 49.17 & +3.83\se{0.8} \\
RRD-Exec & 54.5 & 54.6 & 43.1 & 51.0 & 57.4 & 32.5 & 48.85\se{0.6} &  & 66.3\se{0.8} & +15.2\se{1.4} & +0.287\se{0.009} & \$2.32 &  & 50.24 & +4.90\se{0.6} \\
Veritas & 56.3 & 42.7 & \underline{49.6} & 53.1 & \underline{57.5} & 31.6 & 48.45\se{0.5} &  & 62.6\se{0.7} & +25.2\se{1.5} & +0.217\se{0.010} & \textbf{\$0.31} &  & \underline{52.36} & \underline{+7.03}\se{0.6} \\
\midrule
\rowcolor{oursrow} \textbf{\myname{}} & \textbf{64.1} & \underline{55.5} & \textbf{51.6} & \textbf{58.3} & \textbf{59.8} & 34.3 & \textbf{53.93}\se{0.5} &  & \textbf{77.7}\se{0.7} & \underline{+37.3}\se{1.6} & \textbf{+0.491}\se{0.010} & \$1.70 &  & \textbf{55.49} & \textbf{+10.15}\se{0.6} \\
\bottomrule
\end{tabular}
\par\vspace{3pt}
\begin{minipage}{\textwidth}
\scriptsize\raggedright
\textbf{Bold}: best; \underline{underline}: second best across evaluated methods (gray rows show verifier-free references and the oracle ceiling). Gray $\pm$ values report run-to-run standard deviations.\\
$^\dagger$CTT ($R_4$) build cost includes $\$1.30$/task for build-time LLM judging (peak $R_1$ BoN $44.76\%$) and additionally incurs $\$0.13$/task for online test-time judging.\\
$^\ast$Best CTT-Exec round across $R_0$ to $R_4$; $R_4$ shows the final round, and CTT was not extended beyond $R_4$ as performance already degraded after $R_2$.\\
$^\ddagger$RRD build cost includes $\$3.92$/task for build-time LLM judging and additionally incurs $\$0.63$/task for online test-time judging.
\end{minipage}
\end{table*}

\subsection{Experimental Setup}
\label{sec:exp-setup}

\textbf{Dataset.}
We evaluate on all six enterprise domains of AutomationBench \citep{shepard2026automationbench}: Finance, HR, Marketing, Operations, Sales, and Support. Each task initializes a populated sandbox environment of stateful SaaS tools and is graded strictly on terminal sandbox state via hidden official assertions, which remain inaccessible throughout verifier generation.

\textbf{Baselines.}
We compare against four ground-truth-free verifier-generation baselines sharing the same frontier S2 model and sandbox evaluation protocol. \textbf{CodeT} \citep{chen2023codet} filters candidate verifier suites via dual execution agreement against sampled rollouts, evaluated at both small and scaled-up budgets. \textbf{Chasing the Tail (CTT)} \citep{zhang2026ctt} iteratively refines natural-language rubrics over off-policy trajectories across rounds; we additionally adapt an executable variant (\textbf{CTT-Exec}) that replaces natural-language rubrics with executable sandbox verifiers under the same iterative refinement loop. \textbf{RRD} \citep{shen2026rrd} recursively decomposes and filters natural-language rubrics by contrasting stronger and weaker rollouts; we additionally adapt an executable variant (\textbf{RRD-Exec}) that applies the same recursive decomposition and filtering pipeline to executable sandbox verifiers. \textbf{Veritas} \citep{zhang2026veritas} uses a coding-agent harness to synthesize an executable binary Python verifier from task specifications and sandbox state dumps with probe-and-repair. All model versions, verifier-free references, hyperparameters, and compute configurations appear in \cref{app:protocol}.

\textbf{Metrics.}
For offline evaluation, every generated verifier suite is scored on a shared frozen pool of unguided rollouts generated across multiple solver models and reasoning efforts (details in \cref{app:protocol}). We report five offline metrics:
\begin{itemize}
  \item \textbf{BoN selection (\%)}: task pass rate when selecting the highest-scoring rollout in the frozen pool (with uniform tie-averaging), per domain and overall, capturing top-1 selection utility.
  \item \textbf{ROC-AUC (\%)}: area under the receiver operating characteristic curve across all passing and failing rollouts in the frozen pool, measuring threshold-free pass-fail discrimination.
  \item \textbf{Normalized Balanced Accuracy ($\text{BA}_{\text{norm}}$, \%)}: accuracy in determining true task success under strict conjunctive suite satisfaction, defined as $\text{TPR} + \text{TNR} - 1$ \citep{yin2026verifierbench}.
  \item \textbf{Pearson $r$}: within-task linear correlation between suite scores and continuous official partial credit, measuring fine-grained alignment with partial task progress.
  \item \textbf{Build cost (\$/t)}: full-pipeline per-task token cost computed from published API pricing, including published single-pass S1 pricing (\cref{app:protocol}).
\end{itemize}
To evaluate downstream utility, we measure \textbf{verifier-guided task completion} by adapting Parallel-Distill-Refine (PDR) \citep{madaan2025pdr,kim2026agenticpdr}, a test-time scaling framework that generates parallel rollouts and iteratively refines them. Starting from identical blind frontier rollouts, each method uses its verifier suite to select the best rollout and, whenever verifiers detect unsatisfied criteria, to guide internal refinement and select the best final rollout. We report final official \textbf{Pass (\%)} under uniform tie-averaging alongside the improvement \textbf{$\Delta$ (pp)} over base GPT-6.2 Sol (high) Pass@1.

\subsection{Main Results Against SOTA Baselines}
\label{sec:exp-main}

\textbf{\myname{} achieves state-of-the-art overall verifier quality and guided completion.}
As shown in \cref{tab:main}, \myname{} delivers the strongest overall discriminativeness (BoN selection, ROC-AUC, and Pearson $r$) and downstream guidance quality, together with top-tier judgment accuracy ($\text{BA}_{\text{norm}}$). Across individual enterprise domains, \myname{} consistently stays at the top tier of BoN selection, and it yields the largest lift in verifier-guided task completion over both base Pass@1 and unguided refinement. Notably, \textsc{Veritas} is the strongest baseline on guided task completion and enjoys a substantial observability advantage: its Python verifier, synthesized via a strong coding-agent harness, receives complete pre- and post-execution database dumps plus full dialogue transcripts when judging rollouts, seeing far more raw internal state than \myname{}'s tool-only verifiers. Even with this extra visibility, \textsc{Veritas} still trails \myname{} across judgment accuracy, discriminativeness, and guided task completion.

\textbf{Compute scaling and build efficiency.}
Beyond headline accuracy, existing baselines struggle to convert extra compute into stronger verifiers. Scaling \textsc{CodeT} to larger verifier bundles and rollout pools multiplies build cost nearly eightfold without improving verifier quality or guidance; multi-round \textsc{CTT-Exec} degrades across refinement rounds without sandbox grounding; and \textsc{Veritas} is a single-pass specification-driven harness that does not scale iteratively with additional compute. In contrast, \myname{} efficiently converts build compute into strong overall verifier quality and guidance.

\begin{table*}[t]
\centering
\caption{\textbf{Ablation study on AutomationBench.} Controlled component ablations of \myname{} removing grounding, adversarial probing, or the S1 compute investor (replaced by uniform minimum/maximum grounding effort or S2 as investor) under the identical evaluation protocol as \cref{tab:main}.}
\label{tab:ablations}
\small
\setlength{\tabcolsep}{10.2pt}
\begin{tabular}{@{}lrrrrrp{0pt}rr@{}}
\toprule
 & \textbf{BoN} & \textbf{ROC-AUC} & \textbf{BA$_{\text{norm}}$} & \textbf{Pearson} & \textbf{Build} & & \multicolumn{2}{c}{\textbf{Guided completion}} \\
\cmidrule(lr){8-9}
\textbf{Variant} & (\%) $\uparrow$ & (\%) $\uparrow$ & (\%) $\uparrow$ & $r$ $\uparrow$ & (\$/t) $\downarrow$ & & \textbf{Pass} (\%) $\uparrow$ & $\Delta$ (pp) $\uparrow$ \\
\midrule
\rowcolor{oursrow} \textbf{\myname{}} & \textbf{53.93}\se{0.5} & \textbf{77.7}\se{0.7} & +37.3\se{1.6} & \textbf{+0.491}\se{0.010} & \$1.70 & & \textbf{55.49} & \textbf{+10.15}\se{0.6} \\
\quad w/o grounding & 52.51\se{0.7} & 74.7\se{0.8} & +14.3\se{1.5} & +0.435\se{0.010} & \$0.54 & & 53.12 & +7.79\se{0.9} \\
\quad w/o probing & 51.55\se{0.5} & 74.5\se{0.7} & +39.0\se{1.7} & +0.461\se{0.008} & \$0.54 & & 54.19 & +8.86\se{0.5} \\
\quad w/o S1 investor: & & & & & & & & \\
\qquad fixed-min & 51.92\se{0.6} & 75.1\se{0.7} & +24.3\se{1.7} & +0.456\se{0.009} & \$1.12 & & 54.08 & +8.75\se{0.7} \\
\qquad fixed-max & 52.84\se{0.5} & 76.1\se{0.6} & \textbf{+41.3}\se{1.4} & +0.483\se{0.008} & \$2.72 & & 52.67 & +7.33\se{0.6} \\
\qquad S2 as investor & 50.36\se{0.5} & 72.1\se{0.7} & +28.2\se{1.5} & +0.411\se{0.009} & \$0.89 & & 52.07 & +6.74\se{0.6} \\
\bottomrule
\end{tabular}
\par\vspace{3pt}
\begin{minipage}{\textwidth}
\scriptsize\raggedright
\textbf{Bold}: best across ablation variants on each quality metric. Gray $\pm$ values report run-to-run standard deviations.
\end{minipage}
\end{table*}

\textbf{Natural-language rubrics underperform executable verifiers and add heavy judging overhead.}
On stateful tasks supporting executable verification, natural-language rubric baselines (\textsc{CTT} and \textsc{RRD}) fall substantially behind executable verifiers across most metrics (with rubric \textsc{CTT} degrading guided completion below base Pass@1). This gap reflects a state-observability mismatch: natural-language judges inspect compressed conversation traces rather than directly querying terminal sandbox state, making them prone to missing state mutations or hallucinating failures. Moreover, non-executable rubrics incur steep per-rollout LLM judging costs in both synthesis and online test-time scaling, whereas executable verifiers run deterministically at zero marginal judging cost.

\subsection{Ablation Study}
\label{sec:exp-ablations}

To isolate the effects of grounding, adversarial probing, and S1 compute investment, \cref{tab:ablations} evaluates three families of controlled ablations against full \myname{} (three adversarial probing rounds following the initial round): \textsc{w/o grounding} accepts proposed verifiers directly without sandbox grounding; \textsc{w/o probing} stops after the initial round without adversarial probing; and \textsc{w/o S1 investor} replaces S1 with three alternatives: \textsc{fixed-min} and \textsc{fixed-max}, which uniformly assign every verifier the minimum or maximum grounding effort (single-checkpoint vs.\ full-budget exploration) that S1 can allocate, and \textsc{S2 as investor}, which places S2 in S1's role to output verbalized investment scores under the shared gate.

\textbf{Grounding is essential for judgment accuracy and reliable guidance.}
Comparing \myname{} against \textsc{w/o grounding} in \cref{tab:ablations} shows that removing grounding causes judgment accuracy ($\text{BA}_{\text{norm}}$) to collapse sharply, as ungrounded proposals falsely reject valid completions. This degradation carries over into weaker discriminativeness and lower guidance quality, where unsound verifiers trigger unnecessary or misleading repairs.

\textbf{Adversarial probing strengthens discrimination and selection.}
Comparing full \myname{} against \textsc{w/o probing} isolates the outer discovery loop. Single-round grounding already yields well-grounded suites with strong judgment accuracy and competitive guided completion, yet it lags noticeably on BoN selection and ROC-AUC (and still trails full \myname{} on guided completion) because static initial proposals miss hidden criteria. Adding adversarial probing substantially improves discriminativeness (BoN selection, ROC-AUC, and Pearson $r$) and guidance quality, reflecting broader coverage of task criteria beyond the initial round at only a modest trade-off in conjunctive $\text{BA}_{\text{norm}}$.

\textbf{System~1 compute investment achieves the best quality-cost return, matching or even exceeding maximum grounding effort.}
Across the \textsc{w/o S1 investor} variants in \cref{tab:ablations}, scaling uniform effort from \textsc{fixed-min} to \textsc{fixed-max} improves judgment accuracy ($\text{BA}_{\text{norm}}$) and offline discriminativeness, confirming that additional grounding compute helps. Replacing S1 with \textsc{S2 as investor} degrades every quality metric sharply because verbalized S2 confidence concentrates near the endpoints and stops exploration prematurely. Strikingly, \myname{} not only surpasses \textsc{fixed-min} and \textsc{S2 as investor}, but matches or even exceeds \textsc{fixed-max} in discriminativeness and guidance quality at substantially lower build cost: this suggests that, rather than enforcing maximum strictness everywhere, withholding extra exploration on already sound verifiers prevents overthinking (\cref{sec:theory}) and yields a stronger result on balance.

\section{Related Work}
\label{sec:related}

\textbf{System~1 decision models and agent harnesses.}
Recent System~1 (S1) decision models are trained to emit calibrated probability distributions over structured choices in a single forward pass without chain-of-thought generation \citep{antunes2026ndm,allahyar2026glide}. Across emerging agent frameworks, S1 models are predominantly deployed as fast, low-cost substitutes or routing gates for System~2 (S2) language models: replacing routine harness decisions or gating tool actions \citep{li2026fast,shoham2026jevact}, escalating uncertain inputs in one shot \citep{li2026anys1}, improving harnesses asynchronously around fast S1 executors \citep{lai2026jevrsi}, or triggering S2 rescue upon detected loops \citep{yu2026looproute}. However, systematic benchmarks across eighteen S1 models find that standalone S1 accuracy drops when locating errors or verifying complex agent trajectories \citep{shan2026as1bench}, while perturbation audits examine framing sensitivity \citep{delaunay2026audit}. Most closely related to our work, \citet{wang2026conditional} study conditional S1-S2 interaction by fitting an online utility predictor to screen valuable S2 executions before running them and bound selection regret by predictor error. Unlike one-sided escalation or pre-execution screening, our compute-investment model accounts for spoilage when extra exploration degrades sound verifiers and ties regret directly to calibration and resolution. Rather than substituting for S2 or refitting a task-specific predictor online, \myname{} therefore deploys a zero-shot S1 model across iterative grounding checkpoints as a compute investor governing stateful S2 exploration and verifier revision while grounding decisions ultimately rely on S2.

\textbf{Ground-truth-free verifier generation.}
Automated evaluation for autonomous agents spans four main directions. First, \emph{rubric-based methods} score trajectories in natural language via LLM-as-a-judge \citep{zheng2023judging}, iterative tail-chasing refinement \citep{zhang2026ctt}, recursive rubric decomposition \citep{shen2026rrd}, or adaptive rubric learning with memory tuning and adversarial probing from expert references \citep{xu2026sibylsense}; while broadly applicable across open-ended domains, natural-language rubrics inspect trace summaries rather than terminal sandbox state and incur per-rollout judging cost. Second, \emph{agent-as-a-verifier} frameworks deploy interactive agents at evaluation time to gather environmental evidence per trajectory \citep{zhang2026veriharness,sun2026agentverifier,lin2026vbd}, offering flexibility at the cost of per-rollout agentic judging compute, whereas \myname{} amortizes sandbox exploration into a reusable executable suite. Third, \emph{executable verifier generation} synthesizes programmatic verifiers directly without ground truth via dual execution agreement over sampled rollouts \citep{chen2023codet}, specification-driven coding-agent authoring with probe-and-repair \citep{zhang2026veritas}, LLM filtering of sandbox verifiers \citep{liu2026vera}, or verifier-harness co-evolution \citep{xu2026ucoe}; \myname{} complements this line by coupling S1-invested iterative sandbox grounding with rollout-blind verification and adversarial probing. Finally, recent \emph{benchmarks} such as VerifierBench \citep{yin2026verifierbench} highlight that synthesized executable verifiers frequently over-reject valid completions through overly restrictive predicates, motivating our joint focus on soundness and coverage on stateful environments such as AutomationBench \citep{shepard2026automationbench}.

\section{Discussion and Limitations}
\label{sec:discussion}

\textbf{System~1 as a general compute investor.}
Although we instantiate S1 compute investment in verifier generation, the same role applies naturally whenever an agent must decide whether gathering additional evidence justifies further S2 exploration (such as running extra diagnostics in debugging or checking additional sources in research) while S2 remains responsible for active exploration and grounding decisions. In our setting, scoring objective environment observations independently of S2's reasoning prose is what makes single-pass S1 allocation effective.

\textbf{Limitations and future work.}
First, our empirical study evaluates a single benchmark (AutomationBench) and a single S2/S1 model pair; validating transfer across broader stateful domains (coding, web, and operating-system tasks) and alternative S2 backbones or open-weight S1 models \citep{allahyar2026glide} is an important next step. Second, we intentionally kept the underlying agent, proposer, and grounder harnesses simple without domain-specific harness optimization, leaving additional performance headroom unexplored. Third, \myname{} currently deploys S1 only along grounding \emph{depth} (deciding how many exploration checkpoints to invest per verifier); extending S1 compute investment to \emph{breadth}, such as gating whether to run additional adversarial probing rounds or re-audit existing verifiers, offers substantially broader leverage.

\section{Conclusion}
\label{sec:conclusion}

We presented \myname{}, a ground-truth-free framework for recursive verifier improvement in autonomous agents, addressing both verifier \emph{soundness} and \emph{coverage}. Formulating verifier grounding as a compute-investment problem shows theoretically that probability calibration and resolution govern expected investment return, motivating a calibrated System~1 decision model as a compute investor governing System~2 sandbox exploration under interpretable stopping thresholds, coupled with iterative adversarial probing to uncover unseen failure modes. Across all six enterprise domains of AutomationBench, \myname{} outperforms ground-truth-free baselines in discriminativeness and guidance quality and delivers top-tier judgment accuracy on a favorable quality-cost Pareto frontier, with controlled ablations demonstrating the distinct contributions of System~1 compute investment and adversarial probing.

\bibliography{references}
\bibliographystyle{icml2027}

\newpage
\appendix
\section{Proofs of Propositions}
\label{app:proofs}

\subsection{Proof of \cref{prop:regret}}
At state $H$ and compute price $\lambda \ge 0$, define the pointwise investment regret
\begin{equation*}
  \rho_\lambda(H) = \bigl(\pi^*_\lambda(H) - \hat{\pi}_\lambda(H)\bigr)\bigl(g(p) - \lambda\bigr).
\end{equation*}
When $g(p)$ and $g(\hat{p})$ lie on the same side of $\lambda$ (both $> \lambda$ or both $\le \lambda$), we have $\pi^*_\lambda(H) = \hat{\pi}_\lambda(H)$ and $\rho_\lambda(H) = 0$. When $g(p) > \lambda \ge g(\hat{p})$, premature finalization incurs $\rho_\lambda(H) = g(p) - \lambda > 0$. When $g(\hat{p}) > \lambda \ge g(p)$, unnecessary continuation incurs $\rho_\lambda(H) = \lambda - g(p) \ge 0$. In all cases,
\begin{equation*}
  0 \le \rho_\lambda(H)
  \le \mathbf{1}\bigl[\lambda \text{ between } g(p), g(\hat{p})\bigr] \cdot |g(p) - \lambda|
  \le |g(p) - g(\hat{p})|
  = (a + b)|p - \hat{p}|.
\end{equation*}
Taking expectations over $H$ and applying Cauchy-Schwarz yields
\begin{equation*}
  0 \le J_\lambda(\pi^*_\lambda) - J_\lambda(\hat{\pi}_\lambda)
  \le (a + b)\,\mathbb{E}\bigl[|p - \hat{p}|\bigr]
  \le (a + b)\sqrt{\mathbb{E}\bigl[(p - \hat{p})^2\bigr]}.
\end{equation*}

Under state-dependent transition rates $(a(H), b(H))$ with $g_H(p) = a(H) - (a(H) + b(H))p$, the pointwise bound $\rho_\lambda(H) \le (a(H) + b(H))|p - \hat{p}|$ yields the same inequality with factor $L = \sup_H (a(H) + b(H))$.

Finally, for the threshold-averaged identity, write the investment cutoff as $c_\lambda = \frac{a - \lambda}{a + b}$. For $\lambda > a$, we have $c_\lambda < 0$, so neither policy invests and investment regret is identically zero. Over non-negative compute prices $\lambda \in [0, a]$, the cutoff spans $c \in [0, \frac{a}{a + b}]$, so integrated regret is bounded by $\frac{(a + b)^2}{2}\,\mathbb{E}[(p - \hat{p})^2]$ (with equality when $b = 0$). Averaging across all operating cutoffs $c \in [0, 1]$ (arising across $\lambda \in [-b, a]$, or under varying error penalties $(\alpha_+, \alpha_-)$ with $\lambda \ge 0$ in \cref{prop:asymmetric}) yields the exact Schervish identity \citep{schervish1989general,hernandezorallo2012unified}:
\begin{equation*}
  (a + b)^2 \int_0^1 \mathbb{E}\Bigl[\mathbf{1}\bigl[c \text{ between } p, \hat{p}\bigr]\,|p - c|\Bigr]\,dc
  = \frac{(a + b)^2}{2}\,\mathbb{E}\bigl[(p - \hat{p})^2\bigr],
\end{equation*}
showing that threshold-averaged investment regret is directly proportional to $\mathbb{E}[(p - \hat{p})^2]$. \qed

\subsection{Proof of \cref{prop:brier} and Sub-Information Optimality}
Write $\hat{p} - Z = (\hat{p} - p) + (p - Z)$ and square both sides. Because $p = \mathbb{E}[Z \mid H]$, we have $\mathbb{E}[p - Z \mid H] = 0$, so the conditional cross-term vanishes:
\begin{equation*}
  \mathbb{E}\bigl[(\hat{p} - Z)^2 \mid H\bigr]
  = (p - \hat{p})^2 + \mathbb{E}\bigl[(p - Z)^2 \mid H\bigr]
  = (p - \hat{p})^2 + p(1 - p).
\end{equation*}
Next, decompose $p - \hat{p} = \bigl(p - r(\hat{p})\bigr) + \bigl(r(\hat{p}) - \hat{p}\bigr)$, where $r(\hat{p}) = \mathbb{E}[Z \mid \hat{p}] = \mathbb{E}[p \mid \hat{p}]$ by the tower property. Conditioning on $\hat{p}$ gives $\mathbb{E}[p - r(\hat{p}) \mid \hat{p}] = 0$, so the second cross-term also vanishes:
\begin{equation*}
  \mathbb{E}\bigl[(p - \hat{p})^2\bigr]
  = \mathbb{E}\bigl[(\hat{p} - r(\hat{p}))^2\bigr] + \mathbb{E}\bigl[(p - r(\hat{p}))^2\bigr].
\end{equation*}
Taking total expectations in the first identity, substituting the second, and plugging $\mathbb{E}[(p - \hat{p})^2]$ into \cref{prop:regret} yields \cref{prop:brier}.

Moreover, for any investor observation $\mathcal{I}$ carrying a sub-information set of $H$ and any $\mathcal{I}$-measurable investment policy $\hat{\pi}$, linearity of $g$ gives
\begin{equation*}
  J_\lambda(\hat{\pi}) = \mathbb{E}\bigl[\hat{\pi}\bigl(g(\hat{p}^*_{\mathcal{I}}) - \lambda\bigr)\bigr],
  \qquad \hat{p}^*_{\mathcal{I}} = \mathbb{E}[Z \mid \mathcal{I}],
\end{equation*}
which is maximized pointwise across every $\lambda \ge 0$ by the plug-in threshold policy $\hat{\pi}^*_{\lambda,\mathcal{I}} = \mathbf{1}[g(\hat{p}^*_{\mathcal{I}}) > \lambda]$. When provisional decision $v$ is withheld from $\mathcal{I}$, confidence estimation on verifier validity $U \in \{0, 1\}$ analogously targets $s^*_{\mathcal{I}} = \mathbb{E}[U \mid \mathcal{I}]$ for an $(\mathcal{I}, v)$-measurable gate. \qed

\subsection{Proof of \cref{prop:asymmetric}}
At checkpoint $t$, let $s = \Pr(\phi_t \text{ is valid and task-required} \mid H_t)$ denote the conditional validity probability of the current verifier $\phi_t$, with soundness penalty $\alpha_+ > 0$ (admitting an unsound verifier), coverage penalty $\alpha_- > 0$ (dropping a required verifier), compute price $\lambda_t \ge 0$, and checkpoint-local improvement and spoilage rates $(a_t, b_t)$:
\begin{itemize}
  \item \textbf{Provisional accept ($v_t = +1$).} The current outcome is suboptimal with probability $1 - s$, where an additional exploration round fixes it (rejecting an unsound verifier or revising a defective required verifier) with probability $a_t$ and saves $\alpha_+$; it is already optimal with probability $s$, where an additional round spoils it with probability $b_t$ and incurs $\alpha_-$. The expected loss reduction from investing another round is
  \begin{equation*}
    a_t\alpha_+(1 - s) - b_t\alpha_- s = a_t\alpha_+ - (a_t\alpha_+ + b_t\alpha_-)s,
  \end{equation*}
  which is at most $\lambda_t$ if and only if
  \begin{equation*}
    s \ge \frac{a_t\alpha_+ - \lambda_t}{a_t\alpha_+ + b_t\alpha_-} = \theta^+_t.
  \end{equation*}
  \item \textbf{Provisional reject ($v_t = -1$).} Rejecting a required verifier is suboptimal with probability $s$, where an additional round recovers it with probability $a_t$ and saves $\alpha_-$; rejecting an unsound verifier is optimal with probability $1 - s$, where an additional round spoils it into a false accept with probability $b_t$ and incurs $\alpha_+$. The expected loss reduction from investing another round is
  \begin{equation*}
    a_t\alpha_- s - b_t\alpha_+(1 - s) = (a_t\alpha_- + b_t\alpha_+)s - b_t\alpha_+,
  \end{equation*}
  which is at most $\lambda_t$ if and only if
  \begin{equation*}
    s \le \frac{b_t\alpha_+ + \lambda_t}{a_t\alpha_- + b_t\alpha_+} = \theta^-_t.
  \end{equation*}
\end{itemize}
Combining both branches yields \cref{eq:asym-oracle,eq:theta-pair} (branch-specific transition rates $(a_{t,\pm}, b_{t,\pm})$ replace $(a_t, b_t)$ accordingly in $\theta^\pm_t$). Applying \cref{prop:regret} separately on $v_t \in \{+1, -1\}$ bounds asymmetric investment regret at any $\lambda_t \ge 0$ by
\begin{equation*}
  \max\bigl(a_{t,+}\alpha_+ + b_{t,+}\alpha_-,\; a_{t,-}\alpha_- + b_{t,-}\alpha_+\bigr)\,\mathbb{E}\bigl[|s - \hat{s}_t|\bigr].
\end{equation*}
\qed

\clearpage
\section{\myname{} Algorithm}
\label{app:algorithm}

\Cref{alg:sibylsense} summarizes the full \myname{} verifier-generation procedure across iterative probing and grounding rounds.\footnote{At initial checkpoint $t = 0$, each draft verifier $\phi_0$ was just proposed by S2, so its provisional decision is initialized to accept ($v_0 = +1$). Before S2 grounding runs, a deterministic pre-test guard ($\text{ok}_0$) routes syntactically broken drafts directly to S2 for inspection and revision.}

\begin{algorithm}[ht!]
  \caption{\myname{} Verifier Generation}
  \label{alg:sibylsense}
  \footnotesize\raggedright
  \begin{algorithmic}[1]
    \STATE \textbf{Input:} Task $x$, sandbox $\mathcal{W}_0$, rounds $R$, checkpoint cap $T$, gates $\{(\theta^-_t, \theta^+_t)\}$
    \STATE Initialize grounded verifier suite $\mathcal{B}_{-1} \gets \emptyset$
    \FOR{round $r = 0, \dots, R - 1$}
      \STATE \textbf{if} $r = 0$ \textbf{then} $(\mathcal{P}_0, O^{\mathrm{prop}}_0) \gets \textsc{Propose}(\mathcal{W}_0, x)$
      \STATE \textbf{else} $\mathcal{C}_r \gets \textsc{Probe}(\mathcal{W}_0, x, \mathcal{B}_{r-1})$; \; $\mathcal{P}_r \gets \textsc{Propose}(\mathcal{W}_0, x, \mathcal{C}_r, \mathcal{B}_{r-1})$; \; $O^{\mathrm{prop}}_r \gets O^{\mathrm{prop}}_0$
      \STATE $\mathcal{G}_r \gets \emptyset$
      \FOR{\textbf{parallel} each distinct verifier $\phi_0 \in \mathcal{P}_r \setminus \mathcal{B}_{r-1}$}
        \STATE $(\text{ok}_0, O^{\mathrm{pre}}_0) \gets \textsc{PreTest}(\mathcal{W}_0, \phi_0)$; \; $O_0 \gets O^{\mathrm{pre}}_0 \cup O^{\mathrm{prop}}_r$; \; $v_0 \gets +1$
        \FOR{checkpoint $t = 0, \dots, T$}
          \STATE $H_t \gets (x, \phi_t, O_t)$ \COMMENT{Evidence Pool (rollout-blind)}
          \IF{$t = T$}
            \STATE \textbf{if} $v_T = +1$ \textbf{then} $\mathcal{G}_r \gets \mathcal{G}_r \cup \{\phi_T\}$
            \STATE \textbf{break}
          \ENDIF
          \IF{\textbf{not} $(t = 0 \land \neg\text{ok}_0)$}
            \STATE $\hat{s}_t \gets \textsc{S1-Investor}(H_t) \in [0, 1]$ \COMMENT{Blind to S2 prose \& $v_t$}
            \IF{$t = 0 \land \hat{s}_0 \le \theta^-_0$}
              \STATE \textbf{break} \COMMENT{Early reject without S2}
            \ELSIF{$(v_t = +1 \land \hat{s}_t \ge \theta^+_t) \lor (v_t = -1 \land \hat{s}_t \le \theta^-_t)$}
              \STATE \textbf{if} $v_t = +1$ \textbf{then} $\mathcal{G}_r \gets \mathcal{G}_r \cup \{\phi_t\}$
              \STATE \textbf{break}
            \ENDIF
          \ENDIF
          \STATE $(\mu_{t+1}, \phi_{t+1}, \delta O_{t+1}) \gets \textsc{S2-Grounder}(\mathcal{W}_0, H_t)$ \COMMENT{Explore, revise, and decide}
          \STATE $v_{t+1} \gets -1$ if $\mu_{t+1} = \textsc{reject}$ else $+1$; \; $O_{t+1} \gets \textsc{Append}(O_t, \delta O_{t+1})$
        \ENDFOR
      \ENDFOR
      \STATE $\mathcal{B}_r \gets \textsc{Deduplicate}(\mathcal{B}_{r-1} \cup \mathcal{G}_r)$
    \ENDFOR
    \STATE \textbf{return} $\mathcal{B}_{R-1}$
  \end{algorithmic}
\end{algorithm}

\clearpage
\section{Evaluation Protocol, Baselines, and Cost Accounting}
\label{app:protocol}

\textbf{Frozen evaluation pool and metric definitions.}
Across all $600$ AutomationBench tasks ($100$ per enterprise domain), every generated verifier suite is evaluated deterministically under strict native assertion execution (runtime exceptions count as non-passing) over a shared frozen pool of $96$ unguided trajectories per task: $32$ rollouts from GPT-5.6 (high reasoning effort), $32$ from GPT-6.2 Sol (low reasoning effort), and $32$ from GPT-6.2 Sol (high reasoning effort). This pool contains zero reference solutions and is strictly disjoint from all verifier-generation inputs. Each trajectory receives a normalized suite score in $[0, 1]$ equal to the fraction of passing verifiers (or the normalized weighted score for CTT and RRD following their original weighting schemes), evaluated against hidden official task grades:
\begin{itemize}
  \item \textbf{BoN selection (\%):} Selects the trajectory achieving the highest verifier suite score in the $96$-rollout pool (averaging official full pass uniformly across ties, or across the whole pool if a suite is empty), averaged equally across all $600$ tasks.
  \item \textbf{ROC-AUC (\%):} Computed within each mixed task (tasks containing both passing and failing trajectories in the pool) as the probability that the verifier suite ranks a passing trajectory strictly above a failing trajectory (counting ties as $0.5$), averaged equally across mixed tasks.
  \item \textbf{Normalized Balanced Accuracy ($\text{BA}_{\text{norm}}$, \%):} Computed on mixed tasks by treating satisfaction of the entire verifier suite as a binary pass prediction, reporting $\text{TPR} + \text{TNR} - 1$ averaged equally across mixed tasks \citep{yin2026verifierbench}.
  \item \textbf{Pearson $r$:} Within-task Pearson correlation between verifier suite scores and official continuous partial credit across the $96$-rollout pool (defined as $0$ when either sequence has zero variance), averaged equally across all $600$ tasks.
\end{itemize}

\textbf{Verifier-guided task completion.}
To measure test-time utility across all $600$ tasks, we adapt Parallel-Distill-Refine (PDR) \citep{madaan2025pdr,kim2026agenticpdr}, which runs parallel initial rollouts, compacts prior trajectories into context, and iteratively refines them. In our verifier-gated protocol, every method starts from the same $4$ unguided GPT-6.2 Sol (high) rollouts per task and scores them with its verifier suite. If any initial rollout satisfies the entire suite, refinement stops immediately; otherwise, the top-$2$ initial rollouts are compacted and placed in context alongside failed-verifier feedback to guide $1$ fresh refinement rollout (up to $30$ turns) followed by up to $1$ in-place polish pass (up to $10$ turns). Finally, all collected checkpoints are scored by the verifier suite and official full pass is averaged uniformly across checkpoints tied for the highest verifier score. \textbf{No verifier (Unguided refine)} runs the identical refinement pass unconditionally on two compacted unguided rollouts without verifier gating or feedback. Natural-language rubric baselines (CTT and RRD) run their verbatim LLM judges.

\textbf{Models, baselines, and hyperparameters.}
Unless explicitly specified, all methods share \textbf{GPT-6.2 Sol} \citep{openai2026gpt62} (high reasoning effort) as the S2 backbone, identical sandbox tool schemas, and strict ground-truth-free verifier generation. \myname{} additionally uses \textbf{Decision-1.1} \citep{microsoft2026decision} as the single-pass S1 compute investor, running $R = 4$ rounds ($R_0$ to $R_3$) with $12$ initial proposals in $R_0$ ($4$ read-only sandbox turns), $6$ non-duplicate proposals per probing round in $R_1$ to $R_3$ ($1$ read-only turn), checkpoint cap $T = 3$, and $2$ adversarial probing chains of depth $2$ per round (up to $30$ turns per rollout, halting a chain once it passes the cumulative suite). In addition to the four baselines below, \cref{tab:main} includes four verifier-free reference points: \textbf{Random selection} (uniform expectation over the $96$-rollout pool), \textbf{Oracle@96} (official upper bound on the pool), \textbf{GPT-6.2 Sol high (Pass@1)} (average single-attempt pass rate across four unguided rollouts), and \textbf{No verifier (Unguided refine)}.
\begin{itemize}
  \item \textbf{CodeT} \citep{chen2023codet} generates multiple independent candidate verifier bundles from initial sandbox inspection and clusters them via dual execution agreement over fresh unguided rollouts, selecting the highest-agreement consensus cluster. We evaluate small ($m = 1$ bundle of $8$ verifiers, $n = 8$ rollouts) and scaled-up ($m = 8$ bundles, $n = 64$ rollouts) budgets using the same tool-only AutomationBench assertion catalog as \myname{}.
  \item \textbf{Chasing the Tail (CTT)} \citep{zhang2026ctt} iteratively updates a weighted rubric across rounds by contrasting top-scoring off-policy trajectories to surface remaining quality gaps. We run the upstream verbatim natural-language rubric pipeline (\textsc{CTT}) using $16$ disjoint high-effort off-policy rollouts across $4$ refinement rounds ($R_0$ to $R_4$, criterion weights in $\{1, 2, 3\}$). To build the executable adaptation (\textsc{CTT-Exec}), we provide the identical AutomationBench tool-only assertion catalog and deterministic sandbox executor used by \myname{}, instructing the same iterative loop to output weighted executable verifiers instead of natural-language rubrics.
  \item \textbf{RRD} \citep{shen2026rrd} recursively decomposes and filters candidate rubrics by contrasting stronger and weaker solver rollouts, pruning redundant or low-discrimination items under weighted aggregation. We run the upstream natural-language pipeline (\textsc{RRD}) using $8$ high-effort and $8$ low-effort rollouts per task, an initial bundle of $8$ criteria, maximum recursion depth $3$, and termination threshold $15$. For the executable adaptation (\textsc{RRD-Exec}), we provide the same AutomationBench tool-only assertion catalog and sandbox executor as \myname{} so that the identical recursive decomposition and filtering procedure outputs executable verifiers.
  \item \textbf{Veritas} \citep{zhang2026veritas} synthesizes a task-specific executable binary Python verifier (\texttt{judge(messages,\ db\_before,\ db\_after) -> bool}) from task specifications and serialized initial sandbox database dumps via specification-driven authoring principles and automated probe-and-repair. We adapt the verbatim Veritas authoring prompt and probe-and-repair contract inside an isolated per-task coding-agent workspace exposing file-reading, Python execution, and checker-writing tools (up to $28$ turns, plus up to $1$ probe-triggered repair pass).
\end{itemize}

\textbf{Cost accounting.}
Full-pipeline build costs sum cache-aware S2 tokens at published API rates for GPT-6.2 Sol at the time of writing \citep{openai2026gpt62} ($\$2.00$ per $1\text{M}$ uncached input tokens, $\$0.10$ per $1\text{M}$ cached input tokens, and $\$10.00$ per $1\text{M}$ completion/reasoning tokens). For \myname{}, single-pass S1 queries are included at published Decision-1.1 API rates at the time of writing \citep{microsoft2026decision} ($\$0.042$ per $1\text{M}$ input tokens; output tokens free), contributing $\approx \$0.03$/task across an average of $63.1$ single-pass queries ($\approx 0.73\text{M}$ input tokens per task).

\end{document}